# IPMAI Cycle Monitor: Interpretable Condition Monitoring for Industrial Robots and Harmonic Drives

Ivo Bukovsky 1), Florian Sobieczky 2), Sebastian Kropatschek 3)

*1) Department of Computer Science, Faculty of Science, University of South Bohemia in České Budějovice, Na Zlaté stoce 1619, 370 05 České Budějovice, Czech Republic, ibuk@prf.jcu.cz*
*2) Software Competence Center Hagenberg GmbH (SCCH), Softwarepark 32a, 4232 Hagenberg, Austria*
*3) Austrian Center for Digital Production (ACDP), Seestadtstraße 27/19, 1220 Vienna, Austria*

**Abstract:** This paper describes one of the cycle-wise condition monitoring system developed within the IPMAI project. A linear neural unit is fitted to each operating cycle. Principal component analysis reveals possible clusters of cycles with similar weights. Learning Entropy quantifies novelty, and saliency maps relate model changes to physical variables. A multilayer perceptron trained on linear neuron weights of labelled cycles classifies operating conditions. Three developed modules cover sub-Nyquist detection and classification of high-frequency perturbations in a simulated PID control loop, industrial robot cycles under varying loads and configurations, and harmonic-drive measurements.

## 1. Introduction

A robot can follow the same programmed motion while drawing different motor currents due to variations in payload or the onset of a fault that may require maintenance. For predictive maintenance [1], this raises a recurring problem in industrial robot monitoring [2]. Which changes in a recorded cycle reflect the task, and which warrant further investigation of the drive?

Motor current carries information about both the load and the transmission. Work [3] estimated payload mass from current measurements during repeated handling operations. Work [4] analysed current over intervals of equal angular displacement to reduce the influence of speed variation on harmonic-drive fault diagnosis. Other studies have examined harmonic drives under varying operating conditions [5] and related vibration signatures to specific faults [6].

Model-based fault detection examines relationships among measured signals [7]. For an engineer interpreting a change, a central question is which measurements contributed to it [8]. In cyclic operation, one way to address this question is to fit the same model independently to each cycle and compare its parameters across repetitions. Neural models that are linear in their learning weights [9] provide one such representation. Principal component analysis [10] reduces redundancy among the model inputs. Learning Entropy [11] assesses novelty from the perspective of a learning system. Previous work has also examined its use when the sampling rate is too low to resolve a disturbance directly [12].

The Austrian–Czech project Interpretable Prescriptive Maintenance using Artificial Intelligence (IPMAI) addresses maintenance planning for machines with harmonic drives [13]. This paper describes how IPMAI Cycle Monitor [14], developed in Work Package 2, applies these methods to simulated disturbances, measured robot cycles, and harmonic drive data.

# 2. IPMAI Cycle Monitor

## 2.1. Software modules

The release [14] comprises three independent modules. The PID Cycle Monitor simulates a closed loop control of a continuous plant where various high frequency perturbaitons (ripples) affect the plant output and these are detected and classified via undersampled measurements, so it demonstrates the potential of this proposed machine-learning based anomaly detection and classificiation. The Robotic Cycle Monitor module compares real industrial robot cycles recorded under different loads and configurations [15]. The Harmonic Drive Cycle Monitor analyses multichannel measurements from a gearbox test setup [16].

## 2.2. Cycle modelling and interpretation of learned weights

A cycle is one repetition of a selected operation. In the industrial robot example, a linear neural unit (LNU) predicts the measured joint velocity from recent values of commanded velocity, motor current and measured velocity. Fitting the LNU independently to each cycle yields one set of weights per cycle. The model is fitted directly to the recorded signals. Its weights describe the relationship between the selected inputs and the response. They have no direct calibration in terms of gear wear. An important practical issue arises when several inputs convey nearly the same information. For example, successive measurements of velocity during a gradual change can be strongly correlated. Different combinations of weights may then give almost identical predictions. A change in the fitted weights could reflect this ambiguity.

Principal component analysis (PCA) combines the inputs into a smaller set of uncorrelated components derived from a reference recording. The software uses the same transformation for subsequent cycles. This reduces redundancy and gives the weights a common basis for comparison. Changing the signal selection, sampling interval or delays calls for a new reference. The weight heat map shows how individual weights vary across cycles. A second PCA is applied to the fitted weight vectors. Each point in the resulting two-dimensional plot represents a cycle. Visual inspection of clusters indicates which cycles have similar model parameters in this projection.

## 2.3. Novelty detection, saliency maps and classification

Learning Entropy (LE) quantifies novelty from the perspective of a learning system. In the robot module, estimates of LE use either the difference from a reference weight vector or the change between successive weight vectors. These comparisons distinguish departure from a fixed baseline from a change since the preceding cycle. A saliency map relates changes in the fitted model to the measured variables and their time delays. When PCA precedes the LNU fit, the calculation expresses the change in terms of the original inputs. A large contribution from motor current indicates sensitivity to that signal. It does not identify the physical cause of the change. When labels are available, the software trains a multilayer perceptron (MLP) as a classifier.

Each training example consists of the weights learned by the LNU for one cycle and the corresponding condition label. The LNU learns the dynamics within a cycle. The MLP learns to distinguish known conditions across cycles. A previously unseen payload illustrates the distinction. It may give rise to a large change in the weights even though the classifier can assign only a known label. The saliency map indicates which inputs contributed to the model change via backward projection of LNU neural weights to its physical input features.

# 3. Application examples

## 3.1. Sub-Nyquist detection and classification in a simulated PID loop

The simulation couples a continuous model of a rotational drive to a discrete proportional–integral–derivative (PID) controller. The reference trajectory, controller settings and drive parameters remain fixed across runs. The imposed disturbance torque varies between runs and acts directly on the drive.

Figure 3.1 shows the disturbance torque selected in the viewer. The first run provides an undisturbed reference. In the second run the torque changes level and reverses direction. In the third, an oscillation accompanies the change in level. The bottom trace shows short transients and horizontal axis are in seconds.

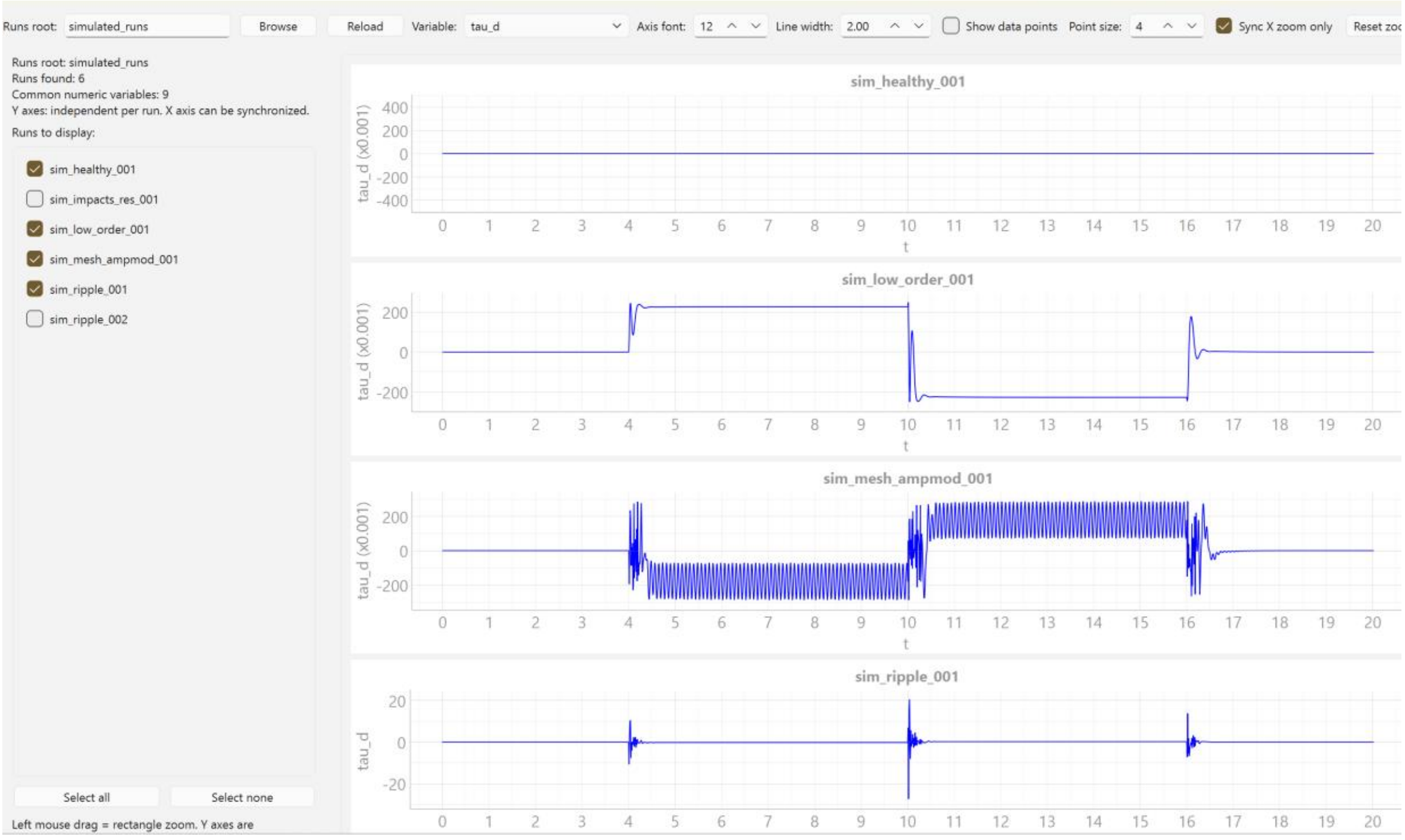

*Figure 3.1. – Example of a module interface showing three disturbance types (including high frequency ripples) injected into continuous plant and to be detected and classified by LNU via low-rate-sampled control loop.*

The controller records the reference, control signal and measured response at 100 Hz, so the corresponding Nyquist frequency is 50 Hz. Some imposed disturbances contain frequency components much higher above the Nyquist limit. The simulated unmeasured disturbances shown in Figure 3.1 are injected into the controlled plan output and do not enter the LNU inputs. Thus, the sub-Nyquist detection in this context concerns the effects of a disturbance on the sampled closed-loop response. The drive and controller may respond differently to two disturbances even when the recordings cannot resolve their oscillations. The analysis does not reconstruct the high-frequency waveform or estimate its frequency.

The simulation poses two questions. First, does a perturbed cycle produce an unusual set of LNU weights relative to undisturbed runs? Second, can an MLP trained on labelled weight vectors distinguish the simulated disturbance types? The first question concerns novelty relative to a reference. The second concerns discrimination among predefined classes.

## 3.2. Industrial robot cycles under varying loads and configurations

The Austrian Center for Digital Production (ACDP) [15] measured the industrial robot cycles on its test bed. The robot repeated a programmed motion under different payloads and configurations. Figure 3.2 shows four signals from the second joint during one recording.

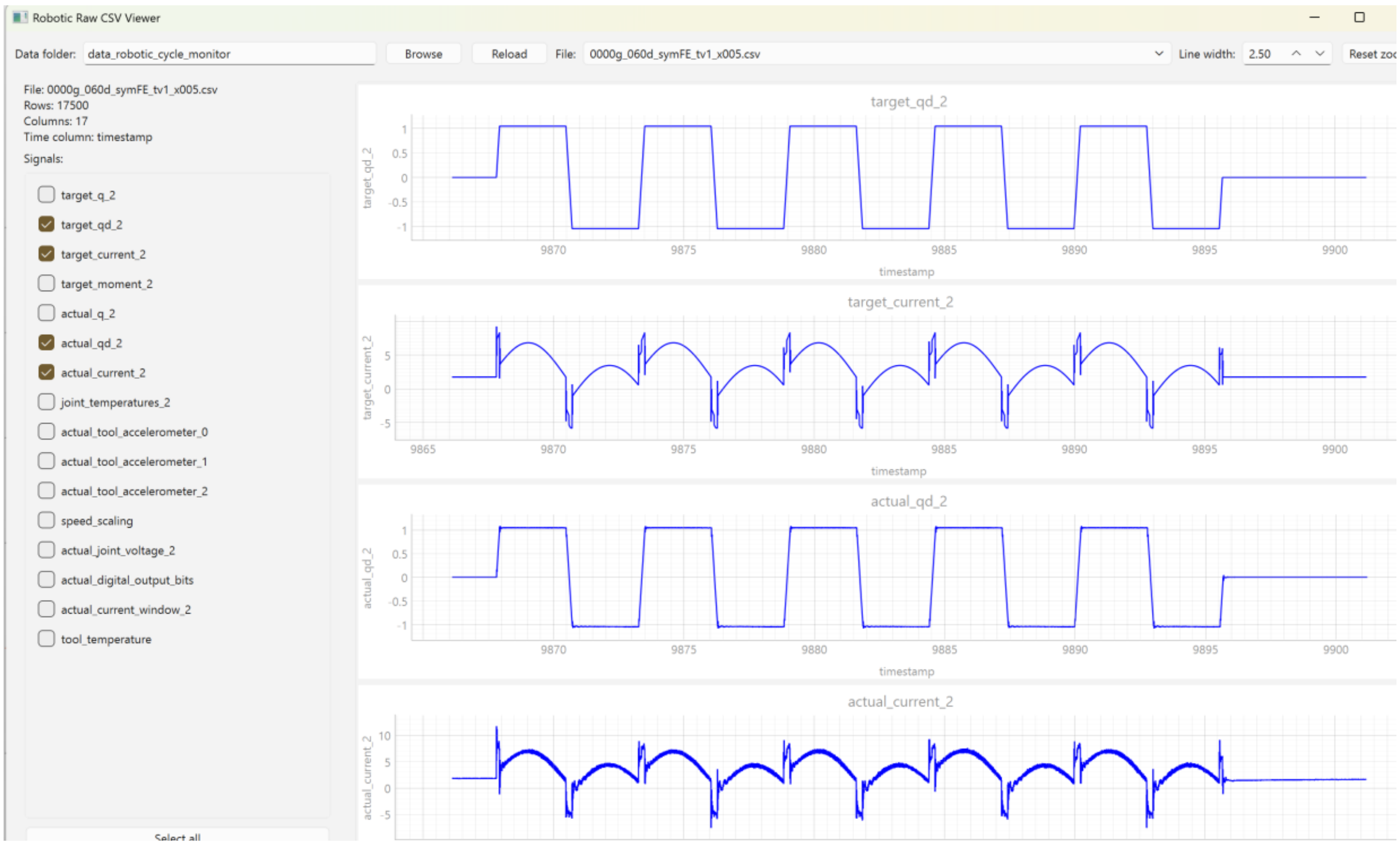

*Figure 3.2. – Example of a module interface for robot joint 2 raw data viewer. From top to bottom, the traces show the target (desired) velocity, target current, measured velocity and measured current, data by [15].*

The two velocity traces follow nearly the same sequence of plateaus. The current traces show pronounced peaks around changes of velocity and vary even within a plateau. A comparison of peak currents across files would lose the distinction between a peak during acceleration and a change during steady motion. The model uses recent signal values to retain this timing information. The payload and configuration labels provide a way to interpret clusters in the PCA plot. Comparing runs at a fixed configuration isolates the variation associated with payload. Comparing runs at a fixed payload addresses the effect of changing the robot configuration. A cluster that follows either setting may represent normal operation.

A familiar payload can produce a large current repeatedly and still yield low LE. Conversely, a new combination of current and velocity may deserve attention even when both signals stay within their usual ranges. If the saliency map indicates a large contribution from recent motor current, a relevant comparison is the current during the same phase of motion in runs with a matching payload. This comparison separates changes associated with acceleration from differences during steady motion. The interpretation of the MLP output probabilities depends on the training labels. For example, a classifier trained on payload categories estimates the load class. A change in the predicted class alone does not necesarily provide any evidence of a joint damage.

### 3.3. Harmonic-drive measurements

INTEMAC (Intemac Solutions, s.r.o.) [16] acquired the harmonic-drive measurements. Figure 3.3 shows four channels from a single recording. The traces share a repeating pattern, with short bursts in the bottom channel near transitions in the upper channels.

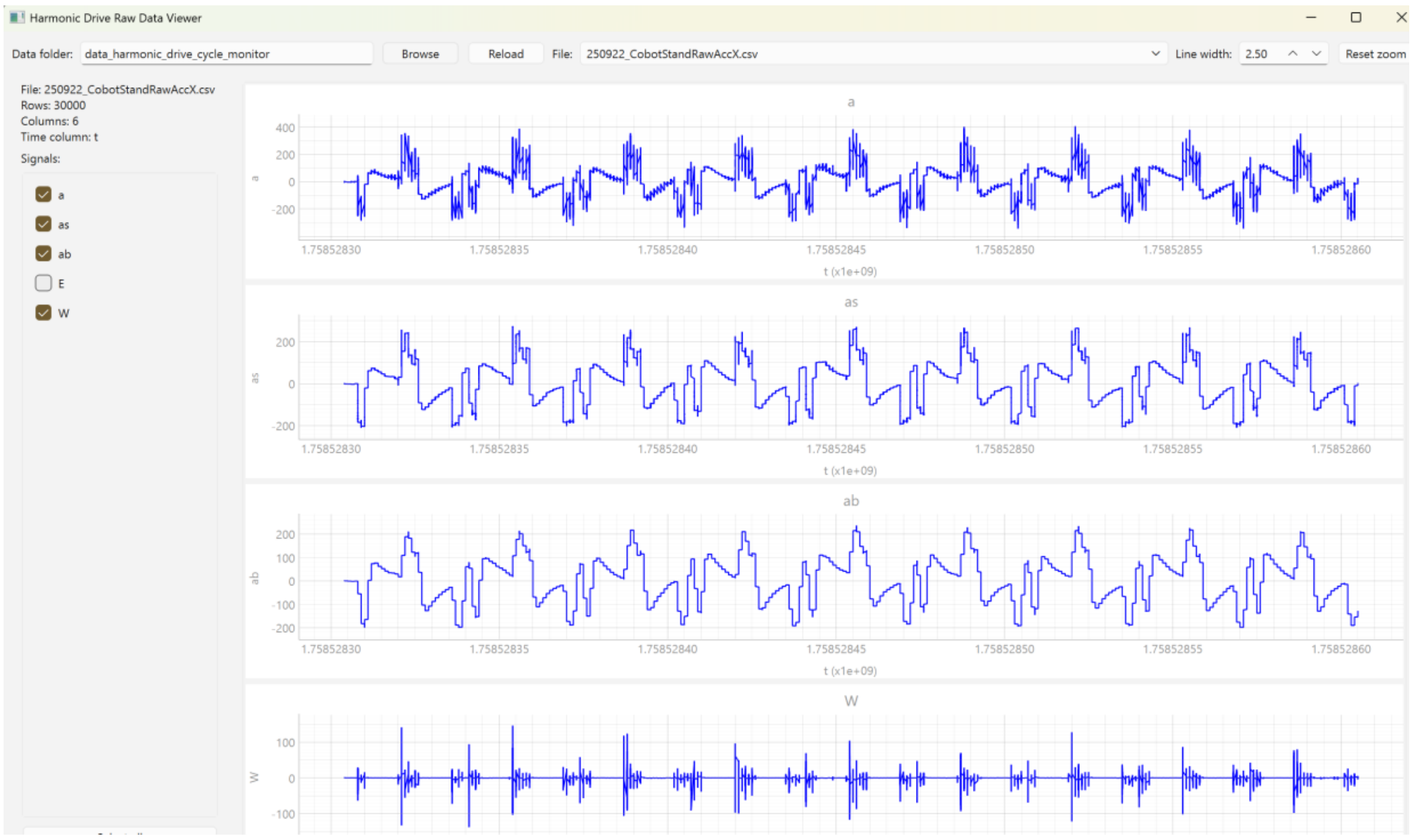

*Figure 3.3. – Recording examples on the harmonic-drive test setup, data by [16 ].*

The comparison in release [14] uses an original recording and a copy in which one response channel was artificially perturbed. All other channels were left unchanged. The comparison concerns how this controlled modification affects the fitted weights and the contributions attributed to the measured inputs. The modified recording represents a known signal change. Associating such a change with a specific failure mechanism would require independent evidence of the physical condition of the transmission.

## 4. Software and data availability

The Python source code, installation instructions and documentation for each module are available at the CELS-USB GitHub repository [14]. The source code is distributed under the MIT licence. Version 1.0.0 is archived on Zenodo.

The relevant extended datasets are planned to be openly published on the IPMAI project related platforms, such as https://github.com/ipmai-interreg, in year 2027.

## 5. Conclusions

The three software modules and their data examples differ in what is known about the source of a system behavior change. In the simulated PID control loop in [14], high-frequency disturbances are injected into the controlled continuous plant output even when their frequencies exceed the Nyquist frequency of the discrete-time control loop. In the robot cycle trials [15], payload and configuration are known sources of variation. In the harmonic drive data [16], only the modification applied to a copy of the measured response is used in the current software release [14].

In each case, the fitted weights describe relationships among recorded signals over a cycle. The interpretation of differences between cycles depends on the reference conditions and the available labels. Evidence of a physical fault requires independent verification. Currently, local Large Language Models (LLMs) are being tested to use the software package [14] and analyze its outputs as a potential part of upper-level monitoring system for predictive maintenance with AI.

## Acknowledgement

This work was funded by the European Union through the IPMAI Interreg ATCZ 2021–2027, ATCZ00060. The authors thank dataPartner s.r.o. and all other partnes for collaboration in the project.

## References

[1] Khan M., Ahmad A., Sobieczky F., Pichler M., Moser B. A., Bukovsky I. A Systematic Mapping Study of Predictive Maintenance in SMEs. IEEE Access, 2022, vol. 10. DOI 10.1109/ACCESS.2022.3200694.

[2] Lei Y., Liu H., Li N., Cao J., Qiao Y., Wang H. Condition monitoring and fault diagnosis of industrial robots: A review. Science China Technological Sciences, 2025, vol. 68, 1110301. DOI 10.1007/s11431-024-2810-2.

[3] Bátrla A., Majidzadeh Gorjani O., Byrtus R., Hercík R. Sensorless Payload Estimation in an Industrial Robot Using Internal Motor-Current Signals. Sensors, 2026, vol. 26, no. 15, 4867. DOI 10.3390/s26154867.

[4] Zhang G., Tao Y., Wang J., Feng K., Han X. A Motor Current Signal-Based Fault Diagnosis Method for Harmonic Drive of Industrial Robot Under Time-Varying Speed Conditions. IEEE Transactions on Instrumentation and Measurement, 2025, vol. 74, 3506710. DOI 10.1109/TIM.2025.3529564.

[5] Jia Y., Li Y., Xu M., Cheng Y., Wang R. A fault diagnosis scheme for harmonic reducer under practical operating conditions. Measurement, 2024, vol. 227, 114234. DOI 10.1016/j.measurement.2024.114234.

[6] Feng Z., Lin R., Zhang Y., Lin Z. Vibration signal analytical models and signature analysis for harmonic drive fault diagnosis. Mechanical Systems and Signal Processing, 2025, vol. 241, 113419. DOI 10.1016/j.ymssp.2025.113419.

[7] Isermann R. Model-based fault-detection and diagnosis – status and applications. Annual Reviews in Control, 2005, vol. 29, no. 1, pp. 71–85. DOI 10.1016/j.arcontrol.2004.12.002.

[8] Cação J., Santos J., Antunes M. Explainable AI for industrial fault diagnosis: A systematic review. Journal of Industrial Information Integration, 2025, vol. 47, 100905. DOI 10.1016/j.jii.2025.100905.

[9] Bukovsky I., Dohnal G., Benes P. M., Ichiji K., Homma N. Letter on Convergence of In-Parameter-Linear Nonlinear Neural Architectures With Gradient Learnings. IEEE Transactions on Neural Networks and Learning Systems, 2023, vol. 34, no. 8, pp. 5189–5192. DOI 10.1109/TNNLS.2021.3123533.

[10] Jolliffe I. T., Cadima J. Principal component analysis: a review and recent developments. Philosophical Transactions of the Royal Society A, 2016, vol. 374, 20150202. DOI 10.1098/rsta.2015.0202.

[11] Bukovsky I., Kinsner W., Homma N. Learning Entropy as a Learning-Based Information Concept. Entropy, 2019, vol. 21, no. 2, 166. DOI 10.3390/e21020166.

[12] Bukovsky I., Kinsner W., Marzova K., Homma N. Potentials of Learning Entropy for Sub-Nyquist and Sub-Noise Anomaly Detection. SICE Festival with Annual Conference, Kochi, 2024, pp. 584–590.

[13] Interreg Austria–Czechia. Interpretable Prescriptive Maintenance using Artificial Intelligence. Project ATCZ00060. https://interreg.at-cz.eu/data/projects/f/27/21.pdf

[14] Bukovsky I. IPMAI Cycle Monitor, version 1.0.0. Zenodo, 2026. DOI 10.5281/zenodo.23477373. https://github.com/CELS-USB/IPMAI-SW-WP2

[15] CDP Center for Digital Production GmbH, Austrian Center for Digital Production (ACDP), Vienna, Austria. Available at: https://acdp.at/ Austrian Center for Digital Production

[16] Intemac Solutions, s.r.o., INTEMAC Research and Innovation Centre, Kuřim, Czech Republic. Available at: https://www.intemac.cz/en/